\documentclass{article}
\usepackage{spconf,amsmath,graphicx}

\usepackage{etoolbox}
\appto{\normalsize}{%
  \setlength{\abovedisplayskip}{4pt plus 1pt minus 1pt}%
  \setlength{\belowdisplayskip}{4pt plus 1pt minus 1pt}%
  \setlength{\abovedisplayshortskip}{4pt plus 1pt minus 1pt}%
  \setlength{\belowdisplayshortskip}{4pt plus 1pt minus 1pt}%
}

\usepackage{enumitem}
\usepackage{float}
\usepackage{multirow}
\usepackage{multicol}
\usepackage{booktabs}
\usepackage{arydshln}
\usepackage{tabularx}
\usepackage{soul}
\sethlcolor{Dandelion} 
\usepackage[dvipsnames]{xcolor}
\usepackage{amssymb}
\usepackage{array}
\usepackage{stfloats}
\newcolumntype{C}{>{\centering\arraybackslash}X}
\setlist{nosep, leftmargin=14pt}

\usepackage{mwe} 

\usepackage{xcolor}
\usepackage{etoolbox}

\usepackage{environ}
\newbool{finalVersion}

\booltrue{finalVersion}

\newcommand{\old}[1]{\ifbool{finalVersion}{}{\textcolor{red}{#1}}}
\newcommand{\draft}[1]{\ifbool{finalVersion}{#1}{\textcolor{blue}{#1}}}

\NewEnviron{old-block}{%
  \ifbool{finalVersion}{}{%
    \color{red}\BODY
  }%
}

\NewEnviron{draft-block}{%
  \ifbool{finalVersion}{%
    \BODY
  }{%
    \color{blue}\BODY
  }%
}

\AddToHook{cmd/subsection/before}{\vspace{-4pt}}
\AddToHook{cmd/section/before}{\vspace{-4pt}}

\usepackage{microtype}

\title{Towards Image-Oriented Supervision via Gene Expression Deconvolution}
\name{Emanuele Carelli$^{1,2}$ \qquad Kazuya Nishimura$^2$ \qquad Hajime Nagahara$^2$}
\address{   $^1$ Politecnico di Torino, Turin, Italy \qquad
            $^2$ The University of Osaka, Osaka, Japan }

\begin{document}
%
\maketitle
\begin{abstract}
Analyzing cellular composition in H\&E-stained whole-slide images typically requires laborious cell-level annotations. To achieve annotation-free estimation, we use spatial transcriptomics with single cell RNA sequencing deconvolution as weak supervision to predict cell-type proportions directly from H\&E patches. However, the discrepancy between molecular identity and visual appearance introduces substantial label noise. We address this with two key components: 1) a gene-to-image category mapping that aggregates morphologically indistinguishable types into visually coherent categories, and 2) a robust training scheme featuring a consistency regularizer and a proportion-aware ensemble. Experiments on three public datasets show that our method outperforms adapted state-of-the-art baselines, and ablations measure the contribution of both components under weak, continuous, and imbalanced supervision.
\end{abstract}
\section{Introduction}
\label{sec:introduction}

Interpreting the cellular composition of tissue is a foundational step toward understanding H\&E stained Whole Slide Images (WSIs), and estimating the proportion of each cell type within an image region is a direct approach to achieving this goal. Computational pathology has approached such cellular recognition largely through supervised learning on human annotations \cite{PanNuke, PanNuke2, lizard, MoNuSeg}. However, building large-scale supervision for cell-type composition is fundamentally difficult: cell-type boundaries are often ambiguous under the microscope, making exhaustive annotation laborious and prone to inter-observer disagreement, so accurate, large-scale proportion annotation remains impractical.

\begin{figure}[t]
  \centering
  \includegraphics[width=\linewidth]{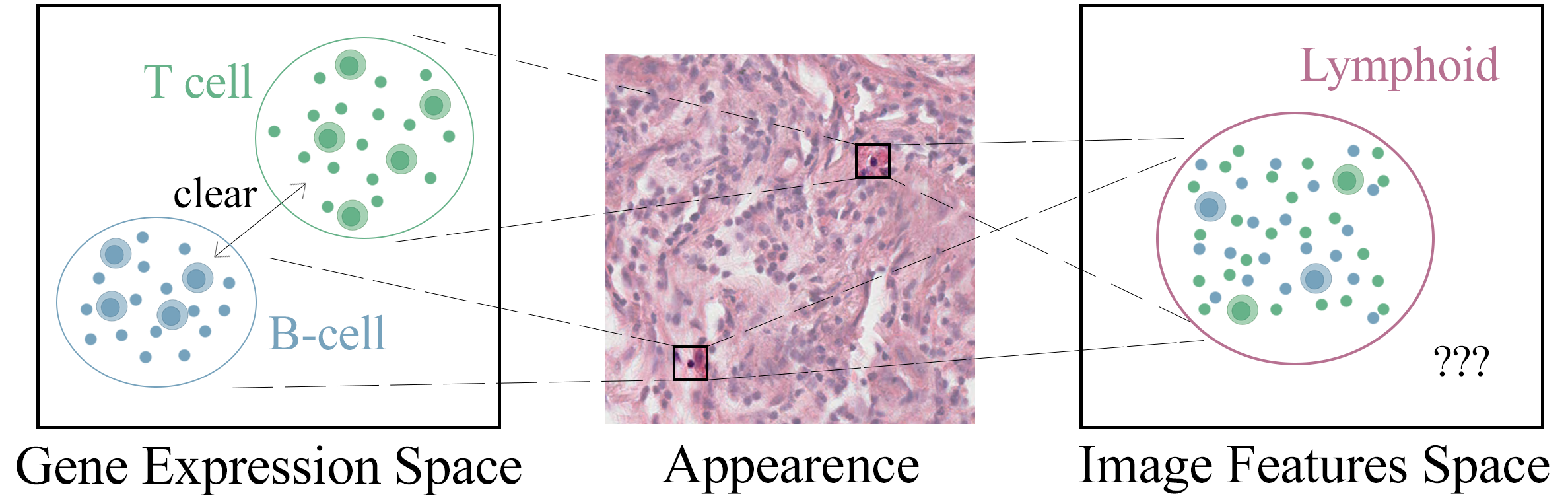}
    \caption{\textbf{Conceptual illustration of the discrepancy between gene and image space.} While distinct cell types (e.g., T and B cells) are clearly separated in the gene expression space (left), their similar morphological appearance (center) leads to a significant overlap in the image feature space (right).}
    \label{fig:motivation}
\end{figure}

Recent advances in spatial biology, particularly Spatial Transcriptomics (ST)~\cite{marx2021method}, have the potential to provide a scalable alternative to manual annotation by enabling simultaneous observation of histological images and spatially resolved gene expression \cite{NisKaz_Leveraging_MICCAISAT2026}. Coupled with computational deconvolution methods that estimate cell-type compositions from spatial gene-expression profiles using single-cell RNA-sequencing (scRNA-seq)  references~\cite{cell2location,deconv,stdeconv}, ST may enable the generation of region-level cell-type proportion labels with reduced reliance on manual annotation.

However, a critical gap remains between molecular identity and visual appearance: as illustrated in Fig.~\ref{fig:motivation}, cells clearly separated in gene-expression space do not necessarily differ visually (e.g., T and B cells). Existing methods mapping image features to cell proportions, such as Hist2Cell~\cite{Hist2Cell}, Hist2MLP~\cite{Hist2MLP} and STPath~\cite{STPath}, often overlook this discrepancy, fitting gene-space proportions directly without accounting for visual discriminability, which lends biological interpretability but falls short of optimizing the underlying image feature extraction.

\begin{figure}[t]
  \centering
  \includegraphics[width=\linewidth]{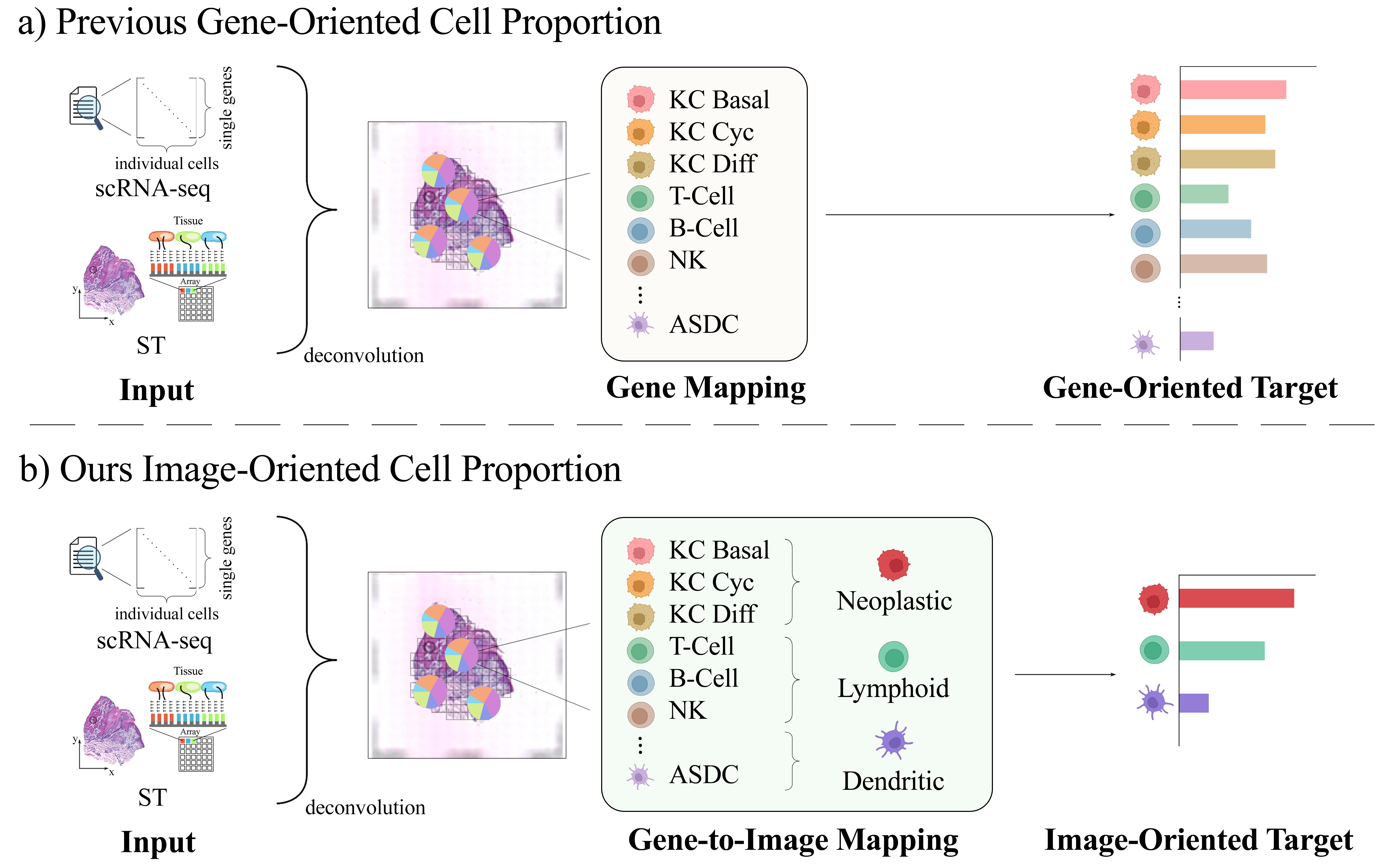}
   \caption{(a) Previous Gene-Oriented Cell Proportion: it define targets based purely on genetic definitions. (b) Ours: Image-Oriented Cell Proportion: we propose gene-to-image mapping that leverages cell hierarchy.\old{ By aggregating fine-grained cell proportions into visually distinct, higher-level morphological categories.}}
   \label{fig:overview}
\end{figure}

To bridge this gap, we formulate the task of predicting image-oriented cell-type proportions from an H\&E patch as a weakly supervised recognition problem, using continuous, patch-level proportion vectors derived from transcriptomic data as supervision, without requiring any manual cell-level annotations. To resolve the granularity mismatch, we propose a \emph{gene-to-image mapping} (Fig.~\ref{fig:overview}) that exploits the hierarchical structure of cell-type annotations to aggregate transcriptomically fine but morphologically inseparable types into visually coherent categories, decoupling training granularity from the target granularity and allowing a single model to be aggregated to any coarser taxonomy at inference.

Even with morphology-aligned labels, learning remains unstable, as continuous proportion supervision is inherently noisy and imbalanced toward dominant cell types; we address this with a \emph{robust training scheme} combining feature-space virtual adversarial training (VAT) and a \emph{proportion-aware ensemble.}

We validate our framework on publicly available three datasets. It outperforms adapted state-of-the-art baselines in both proportion-estimation error and classification accuracy on all three datasets, and ablations indicate that both the gene-to-image mapping and the robust training scheme contribute to the final performance.

\noindent
Our contributions are summarized as follows:
\begin{itemize}
  \item We formulate a new task that predicts image-oriented cell-type proportions directly from H\&E patches, leveraging ST and scRNA-seq as annotation-free supervision.
  \item We propose a \emph{gene-to-image mapping} that aligns
  transcriptomic and morphological granularities through the cell-type hierarchy, removing label noise caused by visually inseparable types and enabling flexible aggregation to arbitrary target taxonomies.
  \item We design a \emph{robust training scheme} combining feature-space
  virtual adversarial regularization and a proportion-aware ensemble, which
  together stabilize estimation under weak, continuous, and imbalanced
  supervision.
  \item We validate our framework on three publicly available datasets, showing accurate and stable proportion estimation.
\end{itemize}

\section{Problem Formulation}
\label{sec:task_setup}

We formulate the task of predicting image-oriented cell-type proportions from patch images as a weakly supervised image recognition problem, integrating ST and scRNA-seq data.

Let $\mathcal{D}_{\mathrm{ST}} = \{(x_i, \boldsymbol{e}_i)\}_{i=1}^{N}$ be the ST dataset, where $x_i$ is an image patch from a WSI and $\boldsymbol{e}_i$ is its gene expression profile. Similarly, let $\mathcal{D}_{\mathrm{sc}} = \{(\boldsymbol{e}^{\mathrm{sc}}_j, c^{\mathrm{gene}}_j)\}_{j=1}^{M}$ denote the scRNA-seq dataset, where $\boldsymbol{e}^{\mathrm{sc}}_j$ is the gene expression profile of a single cell and $c^{\mathrm{gene}}_j \in \mathcal{C}^{\mathrm{gene}}$ is its cell-type label annotated via transcriptomic analysis.

Our goal is to learn a function $\boldsymbol{p}_i = f(x_i)$ that estimates image-oriented cell-type proportions from an input patch $x_i$, leveraging supervision derived from $\mathcal{D}_{\mathrm{ST}}$ and $\mathcal{D}_{\mathrm{sc}}$. Here, $\boldsymbol{p}_i \in [0,1]^{|\mathcal{C}^{\mathrm{img}}|}$ denotes a cell-type proportion vector over the target visual cell category space $\mathcal{C}^{\mathrm{img}}$, satisfying $\|\boldsymbol{p}_i\|_1 = 1$.

For $\mathcal{C}^{\mathrm{img}}$, we adopt the multi-organ cell classification scheme from PanNuke~\cite{PanNuke}, excluding the ``Dead'' class, yielding four target categories: \textit{Neoplastic, Epithelial, Inflammatory, Connective and Soft tissues}. Unlike conventional transcriptomics-based deconvolution, our formulation aims to predict cell-type proportions aligned with visually distinguishable morphological categories.
\section{Method}
\label{sec:method}

\begin{old-block}
    \begin{figure}[t]
      \centering
      \includegraphics[width=1\linewidth]{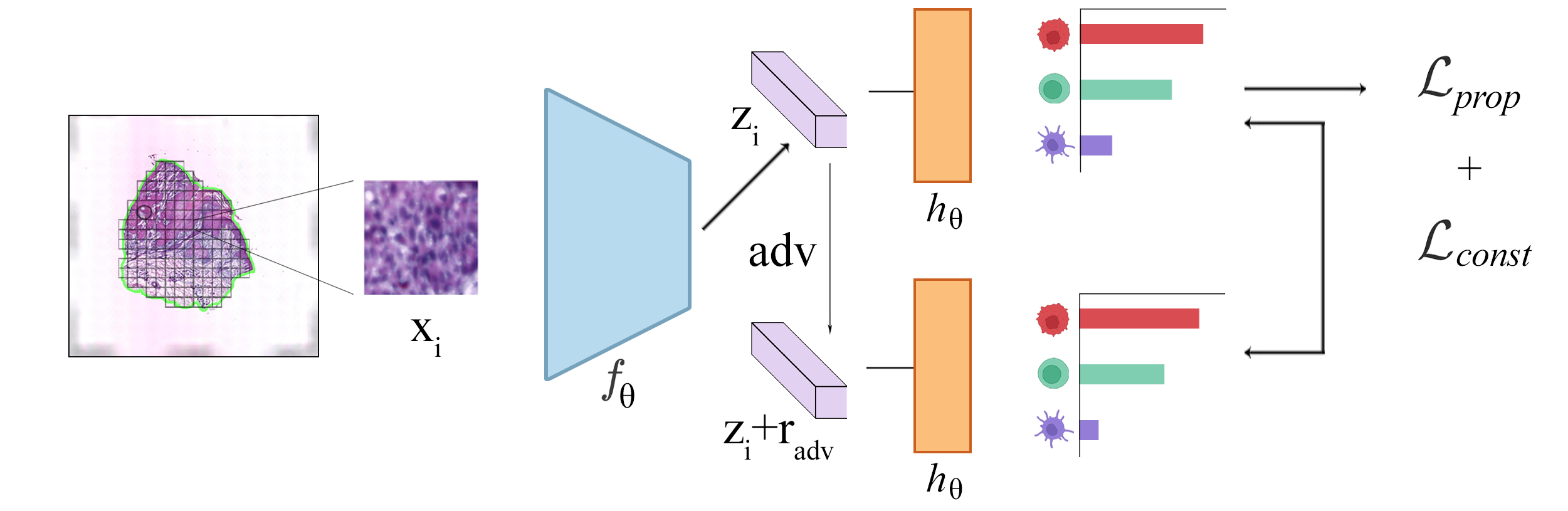}
        \caption{Overview of the proposed training scheme.}
        \label{fig:frameworkoverview}
    \end{figure}
\end{old-block}

\noindent
{\bf Overview.} Our method consists of two primary stages: (i) supervised-label generation via multi-modal transcriptomic data and (ii) robust training of the image-based model. 

\subsection{Supervised-Label Generation via Mapping}

To supervise the image encoder, we first generate cell-type proportion labels from ST data $\mathcal{D}_{\mathrm{ST}}$ and scRNA-seq data $\mathcal{D}_{\mathrm{sc}}$. Specifically, we utilize cell2location~\cite{cell2location}, a Bayesian deconvolution method, to estimate the initial gene-oriented cell abundances $\boldsymbol{a}^{\mathrm{gene}}_i$ for each patch.

\noindent
\textbf{Gene-to-Image Mapping.}
To align these gene-expression profiles with the visual classification scheme, we propose a gene-to-image mapping that transforms $\boldsymbol{a}^{\mathrm{gene}}_i$ into the morphology-oriented proportion vector $\boldsymbol{p}^{\mathrm{mor}}_i$.
The vector $\boldsymbol{a}^{\mathrm{gene}}_i$ is defined over the fine-grained, gene-oriented cell types $\mathcal{C}^{\mathrm{gene}}$, which are not directly suitable as supervision for an image encoder.
This is because distinctions that are salient in gene-expression space are not necessarily reflected in morphology, as illustrated in Fig.~\ref{fig:motivation}.
Cell types with distinct expression profiles may appear nearly identical in H\&E images.
For instance, resting T and B cells exhibit distinct gene-expression profiles, yet their nuclear and cytoplasmic morphologies can be difficult to distinguish in H\&E images~\cite{T&Bcells}.
Supervising the encoder to separate such visually indistinguishable types would force it to predict differences that are not reliably observable in the input, thereby introducing label noise rather than a useful supervisory signal.

We therefore reorganize the cell-type taxonomy to align it with visual morphology.
Leveraging the hierarchical nature of the annotations (Fig.~\ref{fig:overview}), we group multiple gene-level types under a single morphologically coherent category, yielding a \emph{many-to-one} mapping from $\mathcal{C}^{\mathrm{gene}}$ to a coarser morphology-oriented taxonomy $\mathcal{C}^{\mathrm{mor}}$.

We design an ontology-driven mapping algorithm that traverses the cell-type ontology provided by the Ontology Lookup Service (OLS)~\cite{ontology}, assigning each gene-level cell type to a target category at a selected level of granularity.
This enables the same annotations to be systematically mapped to different category granularities.

Formally, we define a binary aggregation matrix
$\mathbf{A} \in \{0,1\}^{|\mathcal{C}^{\mathrm{gene}}| \times |\mathcal{C}^{\mathrm{mor}}|}$,
where $A_{c,k}=1$ if a gene-level cell type
$c \in \mathcal{C}^{\mathrm{gene}}$ is assigned to a morphology-level category
$k \in \mathcal{C}^{\mathrm{mor}}$, and $0$ otherwise.
Each gene-level cell type is assigned to exactly one morphology-level category, satisfying
$\sum_k A_{c,k}=1$
for all $c \in \mathcal{C}^{\mathrm{gene}}$.
The aggregation matrix transforms gene-level cell-type abundances into morphology-level abundances as follows:
\begin{equation}
\boldsymbol{a}_i^{\mathrm{mor}}
= \mathbf{A}^{\top}\boldsymbol{a}_i^{\mathrm{gene}},
\qquad
a_{i,k}^{\mathrm{mor}}
= \sum_{c \in \mathcal{C}^{\mathrm{gene}}}
A_{c,k}\,a_{i,c}^{\mathrm{gene}}.
\end{equation}

Finally, since $\boldsymbol{a}_i^{\mathrm{mor}}$ represents estimated cell counts, we apply $\ell_1$-normalization to obtain the morphology-oriented cell-type proportions used as supervision targets:
\begin{equation}
\boldsymbol{p}_i^{\mathrm{mor}}
= \frac{\boldsymbol{a}_i^{\mathrm{mor}}}
{\|\boldsymbol{a}_i^{\mathrm{mor}}\|_1}.
\end{equation}

Note that the morphology-oriented taxonomy $\mathcal{C}^{\mathrm{mor}}$ used during training is conceptually distinct from the final task-specific target taxonomy $\mathcal{C}^{\mathrm{img}}$.

\subsection{Robust Training of Estimation Model}
\label{sec:robust_training}

Given the morphology-aligned proportions $\boldsymbol{p}_i^{\mathrm{mor}}$ generated in the previous stage, we train an image-based estimator to infer cell-type composition directly from H\&E patches.

\noindent
\textbf{Image-Oriented Estimation Model.}
The estimator consists of a pathology foundation model encoder and a proportion prediction head.
Let $f_{\theta}$ denote the foundation model encoder, pre-trained on large-scale histopathology corpora, and $h_{\phi}$ denote the prediction head that maps patch embeddings to the morphology-oriented cell category space $\mathcal{C}^{\mathrm{mor}}$.
For an input patch $x_i$, the predicted cell-type proportions are given by
\begin{equation}
\hat{\boldsymbol{p}}_i^{\mathrm{mor}}
= \mathrm{softmax}\!\left(h_{\phi}(f_{\theta}(x_i))\right).
\end{equation}

\noindent
\textbf{Inference-Time Aggregation.}
At inference, predictions over $\mathcal{C}^{\mathrm{mor}}$ are aggregated into the target taxonomy $\mathcal{C}^{\mathrm{img}}$ using the same cell-type hierarchy.
We define a binary aggregation matrix
$\mathbf{G} \in \{0,1\}^{|\mathcal{C}^{\mathrm{img}}| \times |\mathcal{C}^{\mathrm{mor}}|}$,
where $G_{j,k}=1$ if morphology-level category $k$ belongs to target category $j$, and $0$ otherwise.
Since each morphology-level category belongs to exactly one target category, $\sum_j G_{j,k}=1$.
The target proportions are obtained as $\hat{\boldsymbol{p}}_i^{\mathrm{img}}
= \mathbf{G}\hat{\boldsymbol{p}}_i^{\mathrm{mor}}$.
Thus, the training and target granularities can be decoupled, allowing the same estimator to support any target taxonomy that is a coarsening of $\mathcal{C}^{\mathrm{mor}}$.
When the two taxonomies coincide, $\mathbf{G}$ is the identity matrix.

\noindent
\textbf{Adaptation Strategy.}
We adopt Low-Rank Adaptation (LoRA)~\cite{lora}, which freezes the pre-trained encoder weights while introducing trainable low-rank updates into its attention projections.

\noindent
\textbf{Proportion Loss.}
We align predictions with the target proportions using
\(
\mathcal{L}_{\mathrm{prop}}
= -\sum_{k \in \mathcal{C}^{\mathrm{mor}}}
p_{i,k}^{\mathrm{mor}}
\log \hat{p}_{i,k}^{\mathrm{mor}}.
\)
The training objective augments this loss with a virtual adversarial regularizer:
\begin{equation}
\mathcal{L}_{\mathrm{total}}
= \mathcal{L}_{\mathrm{prop}}
+ \lambda(\tau)\mathcal{L}_{\mathrm{const}}(x_i),
\end{equation}
where $\mathcal{L}_{\mathrm{const}}$ denotes the consistency regularization loss and $\lambda(\tau)$ is its ramp-up coefficient.

\noindent
\textbf{Consistency Regularization via VAT.}
We adopt Virtual Adversarial Training (VAT) as a consistency regularizer, inspired by its use in LLP-VAT~\cite{llpvat}.
Unlike standard VAT, which perturbs the input $x_i$, we perturb the intermediate feature representation
$\boldsymbol{z}_i=f_{\theta}(x_i)$,
encouraging the prediction head $h_{\phi}$ to remain robust against worst-case variations in feature space.

We first seek the adversarial perturbation that maximizes the divergence between the original and perturbed predictions:
\begin{equation}
\boldsymbol{r}_{\mathrm{adv}}
= \arg\max_{\|\boldsymbol{r}\|_2 \le \epsilon}
\mathrm{KL}\!\left(
\hat{\boldsymbol{p}}_i^{\mathrm{mor}}
\,\middle\|\,
\mathrm{softmax}\!\left(
h_{\phi}(\boldsymbol{z}_i+\boldsymbol{r})
\right)
\right),
\end{equation}
where $\epsilon$ bounds the perturbation magnitude.
The original prediction is treated as a fixed target when optimizing the perturbation.
The resulting consistency loss penalizes the sensitivity of the predictions to this adversarial perturbation:
\begin{equation}
\mathcal{L}_{\mathrm{const}}(x_i)
= \mathrm{KL}\!\left(
\hat{\boldsymbol{p}}_i^{\mathrm{mor}}
\,\middle\|\,
\mathrm{softmax}\!\left(
h_{\phi}(\boldsymbol{z}_i+\boldsymbol{r}_{\mathrm{adv}})
\right)
\right).
\end{equation}

\noindent
\textbf{Proportion-Aware Ensemble Learning.}
An estimator trained on highly imbalanced data may be biased toward majority classes, yielding poor proportion estimates for the long tail.
Conventional imbalance-aware ensembles such as EasyEnsemble~\cite{ensemble} mitigate this problem via resampling but typically rely on hard categorical labels.
Since each patch is supervised by a soft proportion vector $\boldsymbol{p}_i^{\mathrm{mor}}$, we propose a proportion-aware ensemble that uses these proportion labels to construct training subsets.

We first assign each patch its dominant class:
$
c_i
= \arg\max_{k \in \mathcal{C}^{\mathrm{mor}}}
p_{i,k}^{\mathrm{mor}}$.
Based on the dominant-class assignments, we identify the most frequent and second most frequent classes, $c^{\mathrm{maj},1}$ and $c^{\mathrm{maj},2}$, with corresponding patch counts $n^{\mathrm{maj},1}$ and $n^{\mathrm{maj},2}$.
The ensemble size is determined by
$
L
= \mathrm{round}\!\left(
\frac{n^{\mathrm{maj},1}}{n^{\mathrm{maj},2}}
\right)$.
Patches dominated by $c^{\mathrm{maj},1}$ are divided into $L$ disjoint, approximately equal-sized subsets.
Each subset is combined with all remaining patches from the other classes to construct an ensemble training set $\mathcal{D}_{\ell}$, for $\ell=1,\ldots,L$.

On each $\mathcal{D}_{\ell}$, we train an independent estimator
$g_{\ell}(x)
= \mathrm{softmax}\!\left(
h_{\phi_{\ell}}(f_{\theta_{\ell}}(x))
\right)$
using $\mathcal{L}_{\mathrm{total}}$.
At inference, the predictions are averaged across all ensemble members:
\begin{equation}
\hat{\boldsymbol{p}}_i^{\mathrm{mor}}
= \frac{1}{L}
\sum_{\ell=1}^{L} g_{\ell}(x_i).
\end{equation}
The resulting proportions are then aggregated into the target taxonomy via
$\hat{\boldsymbol{p}}_i^{\mathrm{img}}
= \mathbf{G}\hat{\boldsymbol{p}}_i^{\mathrm{mor}}$.

\section{Experiments and Results}
\label{sec:experiments_results}

\noindent
{\bf Dataset.}
We evaluated our framework using cutaneous squamous cell carcinoma (cSCC) and breast cancer datasets. For the cSCC dataset, ST data and corresponding WSIs were obtained from the HEST1k dataset \cite{hest1k}, while matched scRNA-seq data were retrieved from the GEO portal \cite{cscc}. The dataset comprises 12 samples (4 patients). For the breast cancer datasets, ST data and WSIs were obtained from HER2ST~\cite{her2st} and STNet~\cite{stnet}. Unlike cSCC, scRNA-seq data are not patient-matched and were retrieved from cellxgene~\cite{breast-atlas}; HER2ST comprises 27 samples (6 patients) and STNet 68 samples (23 patients). For each dataset, WSIs are an H\&E stained image captured at $20\times$ magnification.

\noindent
{\bf Implementation details.} For scRNA-seq, cells with less than 100 detected genes and genes expressed in fewer than 200 cells were removed, followed by default Cell2location gene selection. For deconvolution, only genes shared between ST and scRNA-seq data were used. \textcolor{black}{We used Phikon-v2\cite{phikon-v2} as Foundation Model}. Models were trained with patient-level cross-validation for 30 epochs (batch size = 16; seed = 42) using LoRA ($r=32$, $\alpha=64$) and Adam ($\mathrm{lr} = 10^{-3}$). Ensemble size L = 4. All settings were fixed across experiments.
Code will be made publicly available upon acceptance.

\noindent
{\bf Evaluation metrics.}
To address cell-type class imbalance, we evaluate both proportion-estimation accuracy and class-detection performance using balanced Root Mean Square Error ($b$-RMSE) and balanced Accuracy ($b$-ACC), respectively.

\subsection{Comparison with state-of-the-art methods}
To establish a rigorous evaluation, we benchmark our framework against established methods designed for similar deconvolution approximation tasks, namely STPath \cite{STPath} and Hist2MLP \cite{Hist2MLP}. For a fair comparison, we integrated their regression/classification heads and losses into our baseline pipeline, using identical features under the same setup. All methods are evaluated on the same four macro-classes defined in Sec.~\ref{sec:task_setup}. Although the breast cancer datasets contain no Epithelial samples, we keep the class in the label space, as our goal is a cohort-independent method whose output does not depend on the classes present in a given cohort.

As shown in Table~\ref{tab:comparison}, our method achieves the lowest $b$-RMSE and the highest $b$-ACC on all three datasets, indicating both a more accurate estimation of cell-type proportions and a more accurate identification of the dominant cell class. Among the baselines, STPath is generally stronger in $b$-RMSE and Hist2MLP in $b$-ACC, whereas our method improves both, reducing \textbf{$\textbf{b}$-RMSE by 9--12} points and increasing \textbf{$\textbf{b}$-ACC by 6--8} percentage points (\%.p.) over the best baseline.

\subsection{Effectiveness of key components}
\label{sec:effect-robust}

We ablate the mapping and the robust training scheme on cSCC, the only dataset with patient-matched scRNA-seq.

\noindent
\textbf{Effect of Gene-to-Image Mapping.}
We observe that several cell populations exhibit distinct transcriptomic profiles while remaining visually indistinguishable in H\&E images, implying that fine-grained labels may induce decision boundaries not supported by morphology.
We thus compare the original 23-cell formulation with 8- and 4- class mappings, where the 8-class configuration further subdivides the 4-class categories.

\textcolor{black}{
Table~\ref{tab:mapping} shows that mapping the 23 gene-expression categories into morphologically coherent classes slightly lowers $b$-RMSE, from 120.11 to 117.47 (8 classes) and 118.12 (4 classes), while $b$-ACC is comparable or slightly higher ($+0.13$ and $+0.96$ \%.p.). All differences are below the inter-patient variability, and the two mappings perform comparably.
}

\noindent
\textbf{Effect of Robust Scheme modules.}
To address noisy and imbalanced deconvolution targets, we evaluate the contributions of VAT and Proportion-aware Ensemble learning.  

Table~\ref{tab:ensemble} shows that VAT lowers $b$-RMSE by about 5 points (123.02 to 118.12) and raises $b$-ACC by 6.5 \%.p. (38.34 to 44.84). Adding the ensemble further lowers $b$-RMSE to 114.53 ($-3.6$) and slightly raises $b$-ACC to 46.02 ($+1.2$), for a total of $-8.5$ points and $+7.7$ \%.p. over the baseline.

\begin{table}[!t]
\vspace*{-6pt}
\caption{\textbf{Comparison with state-of-the-art methods}. Metrics are evaluated over the four classes. }
\label{tab:comparison}
\vspace{3pt}
\centering 

\begin{tabular*}{\columnwidth}{@{\extracolsep{\fill}} lccc @{}}
\toprule
    Dataset & Method & $b$-RMSE ($10^{-3}$, $\downarrow$) & $b$-ACC ($\%$, $\uparrow$)\\ 
\midrule
    \multirow{3}{*}{cSCC}
    & STPath        & \underline{126.74 $\pm$ 27.86} & 29.84 $\pm$ 6.36 \\
    & Hist2MLP      & 172.37 $\pm$ 20.87             & \underline{38.03 $\pm$ 4.55} \\
    & Ours          & \textbf{114.53 $\pm$ 17.88}    & \textbf{46.02 $\pm$ 6.14} \\ 
\midrule 
    \multirow{3}{*}{Her2ST}
    & STPath        & \underline{94.02 $\pm$ 9.44}  & 46.03 $\pm$ 3.21 \\
    & Hist2MLP      & 96.82 $\pm$ 4.36              & \underline{48.40 $\pm$ 3.12} \\ 
    & Ours          & \textbf{85.32 $\pm$ 5.42}     & \textbf{55.97 $\pm$ 3.48} \\
\midrule 
    \multirow{3}{*}{STNet}
    & STPath        & 92.32 $\pm$ 6.59              & 40.20 $\pm$ 4.65 \\
    & Hist2MLP      & \underline{88.99 $\pm$ 14.33} & \underline{44.30 $\pm$ 8.11} \\ 
    & Ours          & \textbf{78.16 $\pm$ 6.30}     & \textbf{50.45 $\pm$ 6.10} \\  
\bottomrule 
\end{tabular*}
\end{table}

\begin{table}[!t]
\caption{\textbf{Effect of Gene-to-Image Mapping}. Metrics are evaluated over the four classes. \old{Tuning regime of the backbone is LoRA, with r = 32 and alpha = 64. }\textit{Abbreviations: \old{Cross-Val = Cross Validation Strategy;}\# Class = number of classes using during training; Ens = Ensemble.}}
\label{tab:mapping}
\vspace{3pt}
\centering
\begin{tabular*}{\columnwidth}{@{\extracolsep{\fill}} cccc @{}} 
\toprule
$\#$ Class & Ens / VAT & $b$-RMSE ($10^{-3}$, $\downarrow$) & $b$-ACC ($\%$, $\uparrow$) \\ 
\midrule
23      & $\times/\checkmark$ & 120.11 $\pm$ 19.69 & 43.88 $\pm$ 7.53 \\
8       & $\times/\checkmark$ & \textbf{117.47 $\pm$ 17.92} & \underline{44.01 $\pm$ 5.15} \\
4       & $\times/\checkmark$ & \underline{118.12 $\pm$ 18.11} & \textbf{44.84 $\pm$ 6.09} \\
\bottomrule
\end{tabular*}
\end{table}

\begin{table}[!t]
\caption{\textbf{Robust Scheme modules.} Metrics are evaluated over
the four classes. \old{Tuning regime of the backbone is LoRA, with r = 32 and alpha = 64. The best value across all configurations is shown in \textcolor{teal}{green}, the best value within each tuning regime is in \textbf{bold}, and the second-best overall is \underline{underlined}. \textit{Abbreviation}: Tun.\ R.\ = Tuning Regime; VAT = Virtual Adversarial Training; Ens. = Ensemble.}}
\label{tab:ensemble}
\vspace{3pt}
\centering
\begin{tabular*}{\columnwidth}{@{\extracolsep{\fill}} cccc @{}} 
    \toprule
    VAT & Ensemble & $b$-RMSE ($10^{-3}$, $\downarrow$) & $b$-ACC ($\%$, $\uparrow$) \\
    \midrule
    $\times$ & $\times$           & 123.02 $\pm$ 22.87 & 38.34 $\pm$ 4.50 \\
    $\checkmark$ & $\times$       & \underline{118.12 $\pm$ 18.11} & \underline{44.84 $\pm$ 6.09} \\
    $\checkmark$ & $\checkmark$   & \textbf{114.53 $\pm$ 17.88} & \textbf{46.02 $\pm$ 6.14} \\ 
    \bottomrule
\end{tabular*}
\end{table}
\section{Conclusion}
\label{sec:conclusion} 

In this paper, we proposed an Image-Oriented Supervision framework that leverages deconvolution-derived cell proportions from ST and scRNA-seq to supervise pathological image classification. We introduced Gene-to-Image Mapping to aggregate cell types into morphology-oriented categories, combined with a proportion-aware ensemble and feature-level VAT for robust training. Results on three datasets show that deconvolution-derived cellular information is a viable supervision source for image-based pathology, reducing reliance on manual annotation.
As a limitation, both training and evaluation rely on deconvolution-derived targets. Future work will include validation on cell-level expert-annotated datasets.

\section{Compliance with ethical standards}
\label{sec:ethics}
This research study was conducted retrospectively using human subject data made available in open access by \cite{hest1k}, \cite{cscc}, \cite{her2st}, \cite{stnet}, \cite{breast-atlas}. Ethical approval was not required as confirmed by the license attached with the open access data.

\section{Acknowledgments}
\label{sec:acknowledgments}
This work was supported by JSPS KAKENHI Grant Number JP26K21391 and JP24KJ2205 and MEXT Supporting Pioneering Research through AI for 1,000 Discovery challenges Program (SPReAD) Japan Grant Number JPMXP1726260906.
Generative AI tools (ChatGPT, Claude, and Gemini)
were used to assist with manuscript editing,
code implementation based on author-designed
pseudocode, and debugging.
All AI-assisted content was reviewed and
verified by the authors.
\bibliographystyle{IEEEbib}
\bibliography{strings,refs}

@String(ICLR = {Int. Conf. Learn. Represent.})

@String(ICLR  = {ICLR})

@incollection{T&Bcells,
  author    = {Cano, R. L. E. and Lopera, H. D. E.},
  title     = {Introduction to {T} and {B} lymphocytes},
  booktitle = {Autoimmunity: From Bench to Bedside},
  editor    = {Anaya, J. M. and Shoenfeld, Y. and Rojas-Villarraga, A. and others},
  publisher = {El Rosario University Press},
  address   = {Bogota (Colombia)},
  year      = {2013},
  month     = {Jul},
  day       = {18},
  chapter   = {5},
}

@ARTICLE{ensemble,
  author={Liu, Xu-Ying and Wu, Jianxin and Zhou, Zhi-Hua},
  journal={IEEE Trans. Syst., Man, Cybern., Part B (Cybernetics)}, 
  title={Exploratory Undersampling for Class-Imbalance Learning}, 
  year={2009},
  volume={39},
  number={2},
  pages={539--550},
  doi={10.1109/TSMCB.2008.2007853}
}

@ARTICLE{Hist2Cell,
  author={Zhao, Weiqin and Liang, Zhuo and Huang, Xianjie and Huang, Yuanhua and Yu, Lequan},
  title={Hist2Cell: Deciphering fine-grained cellular architectures from histology images},
  journal={Cell Genomics},
  year={2026},
  month={Mar},
  publisher={Elsevier},
  volume={6},
  number={3},
  pages={101137},
  issn={2666-979X},
  doi={10.1016/j.xgen.2025.101137},
}

@article{Hist2MLP,
      title={Integrating Pathology Foundation Models and Spatial Transcriptomics for Cellular Decomposition from Histology Images}, 
      author={Yutong Sun and Sichen Zhu and Peng Qiu},
      journal = {arXiv preprint arXiv:2507.07013},
      year={2025},
      eprint={2507.07013},
      archivePrefix={arXiv},
      primaryClass={cs.CV},
      url={https://arxiv.org/abs/2507.07013}, 
}

@article{STPath,
  title       = {Translating histopathology foundation model embeddings into
                 cellular and molecular features for clinical studies},
  author      = {Cui, Saishi and Sui, Zhining and Li, Ziyi and Matkowskyj,
                 Kristina A and Yu, Ming and Grady, William M and Sun, Wei},
  journal     = {bioRxiv preprint 2026.03.17.711896},
  month       = mar,
  year        = {2026},
  doi         = {10.64898/2026.03.17.711896},
}

@article{MoNuSeg,
  title={A Multi-Organ Nucleus Segmentation Challenge},
  author={Kumar, Neeraj and Verma, Ruchika and Anand, Deepak and Zhou, Yanning and Onder, Omer Fahri and Tsougenis, Evangelos and Chen, Hao and Heng, Pheng-Ann and Li, Jiahui and Hu, Fangzhou and Wang, Zhao and Koohbanani, Navid Alemi and Jahanifar, Mostafa and Tajeddin, Niloufar Zarin and Gooya, Ali and Rajpoot, Nasir and Ren, Xiaoxian and Zhou, Shulin and Wang, Qian and Shen, Dinggang and Sethi, Amit},
  journal={IEEE Trans. Med. Imaging},
  volume={39},
  number={5},
  pages={1380--1391},
  year={2020},
  publisher={IEEE},
  doi={10.1109/TMI.2019.2947628},
}

@InProceedings{PanNuke,
author="Gamper, Jevgenij
and Alemi Koohbanani, Navid
and Benet, Ksenija
and Khuram, Ali
and Rajpoot, Nasir",
title="PanNuke: An Open Pan-Cancer Histology Dataset for Nuclei Instance Segmentation and Classification",
booktitle="Digit. Pathol.",
year="2019",
address="Cham",
pages="11--19",
isbn="978-3-030-23937-4"
}

@article{PanNuke2,
  title={PanNuke Dataset Extension, Insights and Baselines}, 
  author={Gamper, Jevgenij and Koohbanani, Navid Alemi and Benes, Ksenija and Graham, Simon and Jahanifar, Mostafa and Khurram, Syed Ali and Azam, Ayesha and Hewitt, Katherine and Rajpoot, Nasir},
  journal={arXiv preprint arXiv:2003.10778},
  year={2020},
}

@article{cell2location,
  title = {Cell2location maps fine-grained cell types in spatial transcriptomics},
  author = {Kleshchevnikov, Vitalii and Shmatko, Artem and Dann, Emma and Aivazidis, Alexander and King, Harvey W. and Li, Te and Elmentaite, Rasa and Lomakin, Artem and Kedlian, Veronika and Gayoso, Adam and Jain, Malvika S. and Park, Jong-Seok and Ramona, Laetitia and Tuck, Elizabeth and Arutyunyan, Anna and Vento-Tormo, Roser and Gerstung, Moritz and James, Liam and Stegle, Oliver and Bayraktar, Omer Ali},
  journal = {Nature Biotechnology},
  year = {2022},
  volume = {40},
  number = {5},
  pages = {661--671},
  doi = {10.1038/s41587-021-01139-4},
}

@inproceedings{lizard,
  title={Lizard: A Large-Scale Dataset for Colonic Nuclear Instance Segmentation and Classification}, 
  author={Graham, Simon and Jahanifar, Mostafa and Azam, Ayesha and Nimir, Mohammed and Tsang, Yee-Wah and Dodd, Katherine and Hero, Emily and Sahota, Harvir and Tank, Atisha and Benes, Ksenija and Wahab, Noorul and Minhas, Fayyaz and Raza, Shan E Ahmed and El Daly, Hesham and Gopalakrishnan, Kishore and Snead, David and Rajpoot, Nasir},
  booktitle={ICCVW},
  pages={684--693},
  year={2021},
}

@article{cscc,
  title={Multimodal analysis of composition and spatial architecture in human squamous cell carcinoma},
  author={Ji, Andrew L and Rubin, Adam J and Thrane, Kim and Jiang, Sijin and Reynolds, David L and Myers, Rachel M and Guo, Michael G and George, Benjamin M and Zhou, Angela and Satpathy, Ansuman T and others},
  journal={Cell},
  volume={182},
  number={2},
  pages={497--514},
  year={2020},
  publisher={Elsevier},
  doi={10.1016/j.cell.2020.05.039}
}

@inproceedings{hest1k,
  author = {Jaume, Guillaume and Doucet, Paul and Song, Andrew H. and Lu, Ming Y. and Almagro-Perez, Cristina and Wagner, Sophia J. and Vaidya, Anurag J. and Chen, Richard J. and Williamson, Drew F. K. and Kim, Ahrong and Mahmood, Faisal},
  title = {HEST-1k: A Dataset for Spatial Transcriptomics and Histology Image Analysis},
  booktitle = {NeurIPS},
  volume = {37},
  year = {2024},
  month = dec,
}

@inproceedings{lora,
  title={LoRA: Low-Rank Adaptation of Large Language Models},
  author={Hu, Edward J and Shen, Yelong and Wallis, Phillip and Allen-Zhu, Zeyuan and Li, Yuanzhi and Wang, Shean and Wang, Lu and Chen, Weizhu},
  booktitle={ICLR},
  year={2022}
}

@inproceedings{llpvat,
  title={Learning from label proportions with consistency regularization},
  author={Tsai, Kuen-Han and Lin, Hsuan-Tien},
  booktitle={Asian Conference on Machine Learning},
  pages={513--528},
  year={2020},
  organization={PMLR}
}

@article{deconv,
  title={{DeconV: Probabilistic Cell Type Deconvolution from Bulk RNA-sequencing Data}},
  author={Gynter, Artur and Meistermann, Dimitri and L{\"a}hdesm{\"a}ki, Harri and Kilpinen, Helena},
  journal={bioRxiv preprint 2023.12.07.570524},
  year={2023},
  month=dec,
  publisher={Cold Spring Harbor Laboratory},
  doi={10.1101/2023.12.07.570524}
}

@article{stdeconv,
  title={Single-cell colocalization analysis using a deep generative model},
  author={Kojima, Yasuhiro and Mii, Shinji and Hayashi, Shuto and Hirose, Haruka and Ishikawa, Masato and Akiyama, Masashi and Enomoto, Atsushi and Shimamura, Teppei},
  journal={Cell Systems},
  volume={15},
  number={2},
  pages={180--192},
  year={2024},
  publisher={Elsevier}
}

@article{stnet,
  title     = {Integrating spatial gene expression and breast tumour
               morphology via deep learning},
  author    = {He, Bryan and Bergenstr{\aa}hle, Ludvig and Stenbeck, Linnea
               and Abid, Abubakar and Andersson, Alma and Borg, {\AA}ke
               and Maaskola, Jonas and Lundeberg, Joakim and Zou, James},
  journal   = {Nature Biomedical Engineering},
  volume    = {4},
  number    = {8},
  pages     = {827--834},
  year      = {2020},
  publisher = {Nature Publishing Group},
  doi       = {10.1038/s41551-020-0578-x}
}

@article{marx2021method,
  title={Method of the Year: spatially resolved transcriptomics},
  author={Marx, Vivien},
  DOI = {10.1038/s41592-020-01033-y},
  journal={Nature Methods},
  volume={18},
  number={1},
  pages={9--14},
  year={2021},
  publisher={Nature Publishing Group US New York}
}

@article{her2st,
  title = {Spatial deconvolution of HER2-positive breast cancer delineates tumor-associated cell type interactions},
  volume = {12},
  number = {1},
  pages = {6012},
  ISSN = {2041-1723},
  DOI = {10.1038/s41467-021-26271-2},
  journal = {Nature Communications},
  publisher = {Springer Science and Business Media LLC},
  author = {Andersson, Alma and Larsson, Ludvig and Stenbeck, Linnea and Salm{\'e}n, Fredrik and Ehinger, Anna and Wu, Sunny Z. and Al-Eryani, Ghamdan and Roden, Daniel and Swarbrick, Alex and Borg, {\AA}ke and Fris{\'e}n, Jonas and Engblom, Camilla and Lundeberg, Joakim},
  year = {2021},
  month = oct
}

@ARTICLE{breast-atlas,
  title     = "A spatially resolved single-cell genomic atlas of the adult
               human breast",
  author    = "Kumar, Tapsi and Nee, Kevin and Wei, Runmin and He, Siyuan and
               Nguyen, Quy H and Bai, Shanshan and Blake, Kerrigan and Pein,
               Maren and Gong, Yanwen and Sei, Emi and Hu, Min and Casasent,
               Anna K and Thennavan, Aatish and Li, Jianzhuo and Tran, Tuan and
               Chen, Ken and Nilges, Benedikt and Kashikar, Nachiket and
               Braubach, Oliver and Ben Cheikh, Bassem and Nikulina, Nadya and
               Chen, Hui and Teshome, Mediget and Menegaz, Brian and Javaid,
               Huma and Nagi, Chandandeep and Montalvan, Jessica and Lev,
               Tatyana and Mallya, Sharmila and Tifrea, Delia F and Edwards,
               Robert and Lin, Erin and Parajuli, Ritesh and Hanson, Summer and
               Winocour, Sebastian and Thompson, Alastair and Lim, Bora and
               Lawson, Devon A and Kessenbrock, Kai and Navin, Nicholas",
  journal   = "Nature",
  publisher = "Springer Science and Business Media LLC",
  volume    =  620,
  number    =  7972,
  pages     = "181--191",
  month     =  aug,
  year      =  2023,
}

@article{ontology,
  title = {OLS4: a new Ontology Lookup Service for a growing interdisciplinary knowledge ecosystem},
  volume = {41},
  number = {5},
  ISSN = {1367-4811},
  DOI = {10.1093/bioinformatics/btaf279},
  journal = {Bioinformatics},
  publisher = {Oxford University Press (OUP)},
  author = {McLaughlin, James and Lagrimas, Josh and Iqbal, Haider and Parkinson, Helen and Harmse, Henriette},
  year = {2025},
  month = may
}

@article{phikon-v2,
  title={Phikon-v2, A large and public feature extractor for biomarker prediction}, 
  author={Filiot, Alexandre and Jacob, Paul and Mac Kain, Alice and Saillard, Charlie},
  journal={arXiv preprint arXiv:2409.09173},
  year={2024},
}

@inproceedings{NisKaz_Leveraging_MICCAISAT2026,
  author    = {Nishimura, Kazuya and Bise, Ryoma and Hirose, Haruka and Kojima, Yasuhiro},
  title     = {Leveraging cell-level spatial transcriptomics as weak supervision for nuclei classification},
  booktitle = {MICCAIW},
  volume    = {LNCS 17252},
  publisher = {Springer},
  year      = {2026}
}

\end{document}